\pdfoutput=1
\documentclass[a4paper,10pt]{article}

\usepackage{cite}
\usepackage{amsmath,amssymb,amsfonts}
\usepackage{amsthm}
\usepackage{algorithm}
\usepackage[noend]{algpseudocode}
\usepackage{booktabs}
\usepackage{multirow}
\usepackage{xspace}
\usepackage{wrapfig}
\usepackage{msrtechreport}
\usepackage{marvosym}

\newcommand{\method}{RoboMemo\xspace}

\newtheorem{theorem}{Theorem}[section]
\definecolor{resultred}{HTML}{C50F1F}
\definecolor{rowgray}{HTML}{F5F5F5}
\newcommand{\familybest}[1]{\textbf{\textcolor{black}{#1}}}
\newcommand{\overallbest}[1]{\fcolorbox{resultred}{red!5}{\familybest{#1}}}

\reportdate{December 2026}
\reportlogo{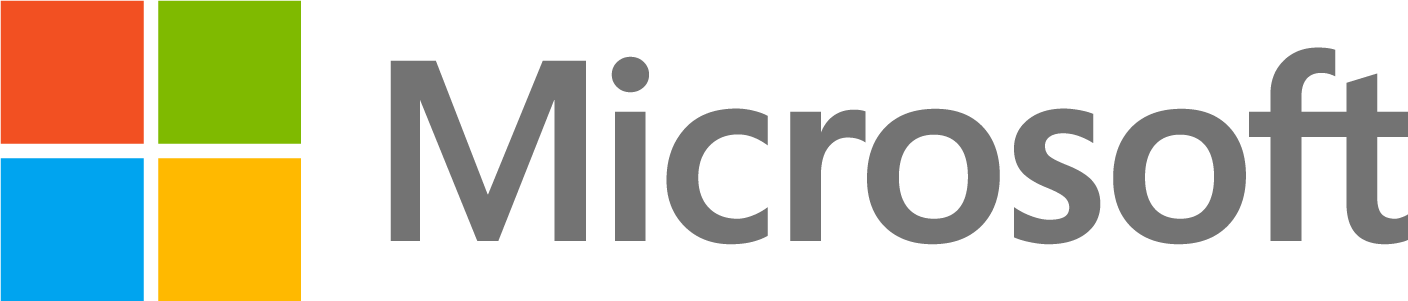}
\reporttitle{RoboMemo}{Semantic-Guided Online Memory for Long-Horizon Vision-Language-Action Policies}
\newcommand{\internmark}{\ensuremath{^{\dagger}}}
\newcommand{\corrmark}{\ensuremath{^{\text{\Letter}}}}
\reportauthors{%
  Shulin~Tian\textsuperscript{1,2,}\internmark,
  Shoukang~Hu\textsuperscript{2,}\corrmark,
  Heecheol~Kim\textsuperscript{2},
  Seongheon~Park\textsuperscript{2,3,}\internmark,
  Yukang~Cao\textsuperscript{1},
  Namiko~Saito\textsuperscript{2},
  Hongyuan~Zhu\textsuperscript{4},
  Yasuyuki~Matsushita\textsuperscript{2},
  Ziwei~Liu\textsuperscript{1,}\corrmark}
\reportaffiliations{%
  \textsuperscript{1}S-Lab, Nanyang Technological University \\
  \textsuperscript{2}Microsoft Research Asia \\
  \textsuperscript{3}University of Wisconsin--Madison \\
  \textsuperscript{4}Independent Researcher}
\reportnote{\internmark Work done during internships at Microsoft Research Asia.\quad
  \corrmark Corresponding authors.}

\hypersetup{
  pdftitle={RoboMemo: Semantic-Guided Online Memory for Long-Horizon Vision-Language-Action Policies},
  pdfauthor={Shulin Tian et al.},
  pdfsubject={Microsoft Research Asia Technical Report}
}

\begin{document}

\makereporttitle

\vspace{10pt}
\begin{abstract}

Long-horizon manipulation is inherently non-Markovian, as successful execution depends on task-relevant events that are no longer observable in the current input. While memory-augmented policies retain past experience, most actions merely move the robot, and only the few that cause a task-relevant change warrant a memory update. Effectively maintaining and utilizing semantic-guided online memory raises two coupled challenges: identifying when the observation stream provides sufficient evidence to record such a change, and how the retained history can be turned into actionable context for subsequent execution.
We introduce \method, a semantic-guided online memory framework that couples memory maintenance with policy execution.
For memory maintenance, a lightweight \textit{Status Head} uses the current and preceding action chunks to anticipate when evidence of a task-relevant change is likely to emerge, while an \textit{execution controller} localizes the corresponding evidence window as execution unfolds.
A frozen \textit{multimodal writer} then determines what semantic change is supported by the collected evidence and adds, revises, or removes memory terms accordingly.
For memory utilization, the retained memory and localized visual evidence are jointly reasoned over to derive a short-horizon subgoal and a task-relevant visual keyframe that condition the vision-language-action (VLA) policy for subsequent execution.
\method achieves 60.13\% average success over the 16 RoboMME tasks and 42.5\% over four real-robot tasks, outperforming the strongest baselines at 56.83\% and 35.0\%. With the same architecture and memory pipeline, it also surpasses the methods proposed with RMBench and RoboMemArena, reaching 76.2\% and 43.5\% task success.

\vspace{5pt}
\reportlink{Code}{\href{https://github.com/microsoft/robomemo}{https://github.com/microsoft/robomemo}}
\reportlink{Page}{\href{https://microsoft.github.io/robomemo/}{https://microsoft.github.io/robomemo/}}
\reportlink{Correspondence}{\href{mailto:shoukanghu@microsoft.com}{shoukanghu@microsoft.com}, \href{mailto:ziwei.liu@ntu.edu.sg}{ziwei.liu@ntu.edu.sg}}

\end{abstract}

\vspace{10pt}
\noindent
\begin{minipage}{\textwidth}
  \includegraphics{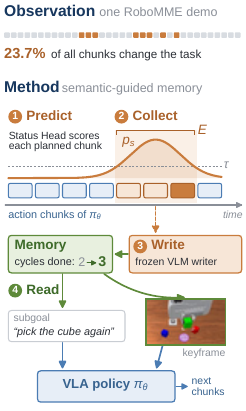}\hfill
  \includegraphics[trim=1.5 9 8.4 1.1,clip,height=197bp]{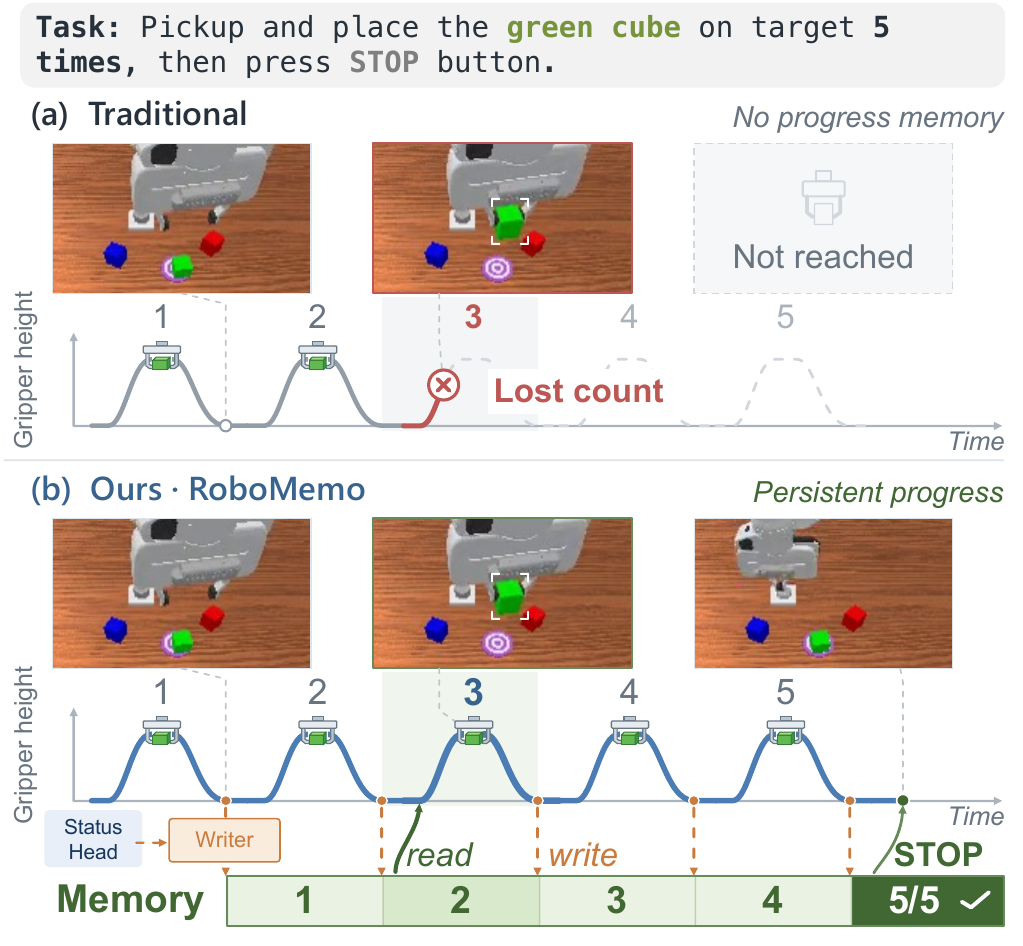}\hfill
  \includegraphics{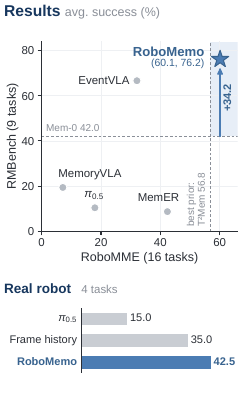}
  \captionsetup{hypcap=false}
  \captionof{figure}{\textbf{Overview of the \method{} framework.} Left: 23.7\% of 16-step segments in the 1,600 RoboMME demonstrations overlap a task-relevant change; \method{} predicts them to time memory updates. Middle: without progress memory, the policy loses count. Right: average success on RoboMME and RMBench.}
  \label{fig:motivation}
\end{minipage}

\clearpage
\section{Introduction}
\label{sec:intro}

Robot manipulation has rapidly progressed from single-skill behaviors~\cite{chi2023diffusion,zhao2023act} toward instruction-following systems~\cite{zitkovich2023rt2}, most recently embodied by vision-language-action (VLA) policies~\cite{kim2025openvla,black2025pi0,black2025pi05,wen2025dexvla,li2024cogact,bjorck2025gr00t,zhang2026retrieval}. Built upon pretrained vision-language models (VLMs) and large demonstration datasets~\cite{oneill2024oxe}, VLA policies map visual observations and language instructions to robot actions. However, they largely assume that the information required for action is available in the current observation and instruction.
Long-horizon manipulation violates this Markovian assumption~\cite{chen2026rmbench}: a robot may need to count completed repetitions~\cite{wei2026cyclemanip}, remember an object observed earlier, track a target after it becomes occluded, or recall whether a prerequisite step has been completed~\cite{torne2026mem}. As demonstrated by RoboMME~\cite{dai2026robomme}, without mechanisms for retaining and recalling such temporally persistent information, even strong VLA policies fail on long-horizon, history-dependent manipulation.

To address the non-Markovian nature of long-horizon manipulation, recent memory-augmented policies retain information from past experiences to inform future actions~\cite{shi2026memoryvla,shi2026memoryvla++,sridhar2026memer,torne2026mem,zhang2026retrieval,wang2026mem}.
Existing approaches differ in when and how past experience is incorporated into high-level reasoning.
Reasoning-based methods with a step-wise plan-act-plan behavior~\cite{zawalski2025ecot} reason after each execution step, providing frequent feedback but incurring substantial reasoning overhead over long horizons~\cite{huang2026fastthinkact, torne2026mem}.
Methods with periodic memory updates~\cite{gupta2025memo,shi2026memoryvla,shi2026memoryvla++,wang2026mem,sridhar2026memer} reduce this cost by sampling or summarizing interaction history at fixed intervals, but their update schedules are agnostic to task progress and may miss task-relevant information between updates.
Methods with a plan-act-verify-plan behavior~\cite{huang2023inner,guo2024doremi} instead monitor execution with a verifier to determine when further reasoning is needed, but often invoke verification at predefined checkpoints, which can inherit the same timing mismatch as periodic memory updates and miss task-relevant information.

We observe that, in long-horizon manipulation, progress through successive subgoals is often accompanied by task-relevant semantic changes, such as completing a prerequisite, finishing a repetition, relocating an object, or hiding one from view. As a fast, System-1 controller, a VLA policy emits action chunks continuously, but most of them merely move the robot: in the 1,600 RoboMME training demonstrations, only 23.7\% of 16-step execution segments overlap such a change, as Fig.~\ref{fig:motivation} illustrates.
A slower, System-2 memory should therefore step in at the few consequential actions, which mark informative moments for both consolidating what has occurred into memory and determining what should be executed next.
These two roles give rise to two coupled challenges: \textbf{1) Memory maintenance} requires determining when the observation stream provides sufficient evidence of a task-relevant semantic change to warrant a memory update; \textbf{2) Memory utilization} requires reasoning over the retained history to derive effective conditions for subsequent policy execution.

The first challenge is inherently temporal, because task-relevant semantic changes unfold over time. We refer to the moment when sufficient evidence becomes available as a \emph{write opportunity}, and to the preceding observations that support the update as an \emph{evidence window}. Localizing this window is critical. In the repeated pick-and-place task in the middle panel of Fig.~\ref{fig:motivation}, previous methods that use past frames as memory can lose count, because the sampled frames from repetitions could look nearly identical.
To address this problem, we draw inspiration from biological motor systems, which use an \emph{efference copy}~\cite{vonholst1950reafferenz,sperry1950neural}, an internal copy of the motor command, to predict the consequences of a movement before sensory feedback arrives~\cite{wolpert1995internal,crapse2008corollary}. Similarly, an upcoming change in task status can be inferred from the planned actions before they are executed.
These changes are important for memory as they are both critical to task progress and compact to store.
By recording the task-status changes caused by the robot's actions, memory thus becomes task-centric, not just what the camera saw.
The second challenge is reasoning over the retained history, because preserving past information does not by itself specify what should be executed next. A previous method~\cite{yang2026eventvla} predicts from VLA features which frames to keep and feeds them back to the policy, leaving this reasoning to the System-1 policy itself.

In this work, we propose \textbf{\method}, a semantic-guided online memorandum memory framework that couples online memory maintenance with policy execution to address both challenges.
For \textbf{memory maintenance}, a lightweight \textit{Status Head} uses the planned action chunk and recent execution context to predict upcoming write opportunities.
A frozen \textit{multimodal writer} then determines what semantic change, if any, is supported by the observations that follow, and adds, revises, or removes memory terms accordingly.
For \textbf{memory utilization}, the retained online memory and localized visual evidence are jointly reasoned over to produce a short-horizon subgoal and a task-relevant visual keyframe that condition the VLA policy for subsequent execution.
In this way, the VLA policy acts as a fast System~1 that runs continuously, while the writer serves as a slower System~2 that is invoked only when the Status Head predicts a task-status change.
We evaluate \method on all 16 tasks in RoboMME, spanning counting, object permanence, reference, and procedural imitation, on two further memory benchmarks, and on a real robot. Our \method{} achieves \textbf{60.13\%} macro-average success and obtains the highest model score on 9 of the 16 tasks on RoboMME.
With the same architecture and memory pipeline, it also surpasses the methods proposed with RMBench~\cite{chen2026rmbench} and RoboMemArena~\cite{lei2026robomemarena}, reaching \textbf{76.2\%} success against 42.0\% for Mem-0 and \textbf{43.5\%} task success against 38.5\% for PrediMem. On four real-robot tasks, it reaches \textbf{42.5\%} average success, compared with 35.0\% for $\pi_{0.5}$~\cite{black2025pi05} with frame history and 15.0\% for $\pi_{0.5}$.

\begin{figure*}[t]
    \centering
    \includegraphics[width=0.98\textwidth]{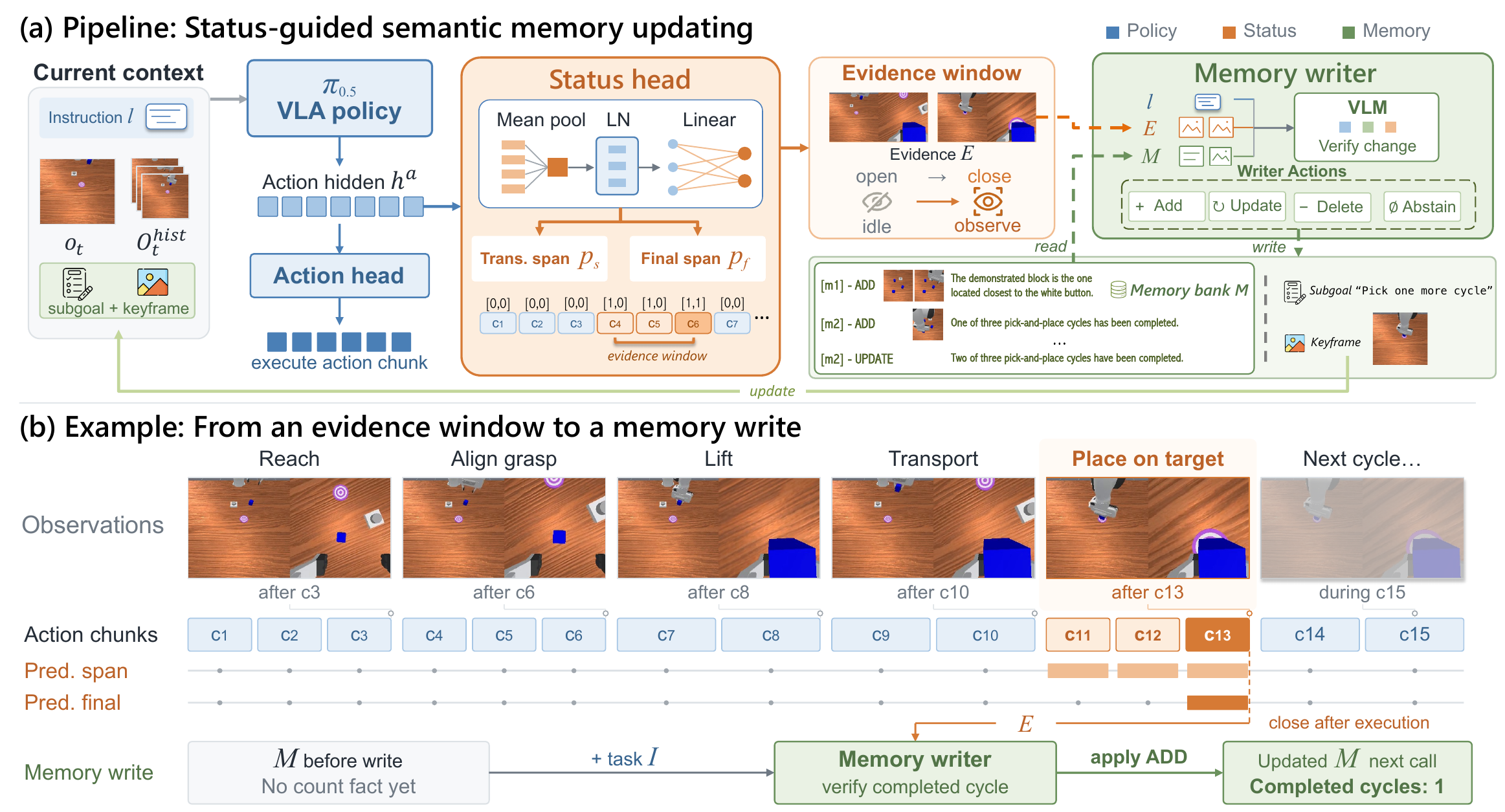}
    \vspace{-6pt}
    \caption{\textbf{Predict--Collect--Write in \method.} \textbf{(a)} The Status Head schedules evidence collection; the writer updates the memory bank from the observed evidence. \textbf{(b)} Executed action chunks provide evidence of a completed cycle.}
    \vspace{-1em}
    \label{fig:overview}
\end{figure*}

\section{Related Work}
\label{sec:related}

\subsection{Memory for Robot Policies}

Long-horizon benchmarks such as CALVIN~\cite{mees2022calvin} and BEHAVIOR-1K~\cite{li2023behavior1k} evaluate extended language-conditioned and household activities, while memory-specific suites explicitly probe information that must be retained or recovered beyond the current observation. MemoryBench~\cite{fang2025sam2act} tests spatial memory and action recall, RMBench~\cite{chen2026rmbench} varies task memory complexity, RoboMME~\cite{dai2026robomme} covers temporal, spatial, object, and procedural memory, and RoboMemArena~\cite{lei2026robomemarena} provides compositional tasks with keyframe annotations. ReMemBench~\cite{shah2026prism} and MIKASA-Robo-VLA~\cite{cherepanov2026mikasa} organize tasks by short-term memory type and controlled information gaps, while IMEP and ChainBench test whether retrieved memory causally changes decisions~\cite{luo2026imep}.

Memory-augmented policies differ in how they represent the past. Implicit approaches retain history within the policy through extended or recurrent context, compressed latent states, or selective representations. These include multiple frames or recurrent features~\cite{jang2025contextvla,li2025cronusvla,xiao2026avavla,lin2026hifvla,lei2026vpwem,tian2025egor1}, moment tokens~\cite{koo2026hamlet}, past-token prediction~\cite{torne2025ptp}, frame- and chunk-level queries~\cite{li2026rememvla}, persistent memory tokens~\cite{cherepanov2026muvla}, gated hierarchical retrieval~\cite{shah2026prism}, continuous-time task beliefs~\cite{liang2026tfp}, and fixed-size recurrent matrix states~\cite{habekost2026smolstm}. Related designs retain native video context~\cite{yin2026simplememvla}, combine a recurrent working state with sparse event memory~\cite{huang2026chainvla}, learn variational temporal abstractions~\cite{liu2026cogmemory}, separate slow semantic and fast control KV views~\cite{ye2026d2vla}, or select action-relevant tokens under a fixed budget~\cite{yu2026divide,shah2026halo}. Explicit approaches instead maintain visual, action, or semantic stores outside the policy state. SAM2Act+ and MemoryVLA retrieve visual or perceptual-cognitive features from memory banks~\cite{fang2025sam2act,shi2026memoryvla}; MAP-VLA, OptimusVLA, and UniMPA retrieve demonstration prompts, trajectory priors, or visual-action entries~\cite{li2025mapvla,li2026optimusvla,li2026unimpa}; and MemER and EventVLA retain task-relevant keyframes~\cite{sridhar2026memer,yang2026eventvla}. Semantic stores include long-term language memory of events~\cite{torne2026mem}, scene and episodic declarative memories~\cite{lin2025echovla}, dynamic 3D spatio-semantic maps~\cite{liu2025dynamem}, and verified physical principles~\cite{li2026physmem}. TRACE indexes delayed visual evidence by executed trajectories~\cite{li2026trace}, while cross-episode methods retrieve or learn from demonstrations in context~\cite{zhang2026retrieval,dong2026demoicl}.

Beyond representation, methods differ in how retained history is consumed and when it is updated. Feature-based methods directly condition action generation on memory representations~\cite{koo2026hamlet,shi2026memoryvla,lin2025echovla,liang2026tfp}, MemER generates subtask instructions from retained frames~\cite{sridhar2026memer}, and TraceVLA renders motion history as visual traces~\cite{zheng2025tracevla}. Recent work also adapts the timing of memory updates: Mem-$\pi$ learns when and what memory to generate~\cite{wang2026mem}, while D$^2$-VLA separates slow and fast memory frequencies~\cite{ye2026d2vla}. Closest to our trigger, EventVLA predicts per-step keyframe probabilities from VLA features and feeds a buffer of selected frames back to the policy~\cite{yang2026eventvla}. Its trigger therefore identifies observations worth retaining. In contrast, \method uses task progress to determine when semantic memory should be revised, focusing on the few actions that cause a task-relevant change. Its Status Head predicts, from planned action chunks, an interval in which a task-relevant transition is expected to unfold. The system then selectively examines the observed outcome with a frozen multimodal writer, updating memory only when the evidence confirms the predicted transition. The writer revises an explicit language memory that summarizes the resulting task state, rather than accumulating a buffer of selected frames.

\subsection{Language Reasoning in VLA Policies}

Language reasoning guides VLA control by introducing explicit intermediate representations between perception and action.
Language-mediated approaches reason over plans, subtasks, motions, or visually grounded features before predicting actions.
Embodied Chain-of-Thought (ECoT)~\cite{zawalski2025ecot} makes such reasoning explicit, while follow-up analysis identifies why it helps and derives lighter training variants that reduce inference cost~\cite{chen2025ecotlite}.
DiffusionVLA~\cite{wen2025diffusionvla} couples autoregressive language reasoning with diffusion-based action generation, OneTwoVLA~\cite{lin2025onetwovla} adaptively switches between reasoning and acting, InstructVLA jointly optimizes embodied reasoning and action generation through vision-language-action instruction tuning~\cite{yang2025instructvla}, and Hume introduces value-guided System-2 reasoning that samples and scores candidate actions~\cite{song2025hume}.
Other approaches externalize reasoning through visual intermediates: CoT-VLA predicts future images as visual subgoals~\cite{zhao2025cotvla}, HALO combines textual reasoning, visual subgoal prediction, and action generation~\cite{shou2026halo}, and Action-Sketcher connects reasoning to control through visual sketches~\cite{tan2026actionsketcher}.

A complementary line of work separates high-level embodied reasoning from low-level action execution. Embodied-reasoning VLMs strengthen the high-level reasoning capability~\cite{tian2026egotools,tian2026vrubrics}: RoboBrain unifies task planning, affordance perception, and trajectory prediction~\cite{ji2025robobrain}, Cosmos-Reason1 generates embodied decisions through long chain-of-thought grounded in physical common sense~\cite{nvidia2025cosmosreason1}, Embodied-R1 learns pointing-based embodied reasoning with reinforced fine-tuning~\cite{yuan2025embodiedr1}, and Gemini Robotics pairs an embodied-reasoning model with a VLA~\cite{gemini2025robotics}.
Hierarchical policies communicate such high-level reasoning to action modules through language instructions~\cite{belkhale2024rth,shi2025hirobot}, latent plans~\cite{huang2025thinkact,huang2026fastthinkact}, predicted subtasks~\cite{black2025pi05}, or dual-system architectures in which a vision-language module conditions a fast action module~\cite{bjorck2025gr00t}, while Long-VLA models subtask progression through phase-aware input masking~\cite{fan2025longvla}.
Despite their different reasoning representations and architectures, these approaches generally invoke reasoning according to the policy's inference schedule, whether at every step, at a fixed rate, or at policy-selected switching points, so frequent deliberation can accumulate substantial latency over long horizons~\cite{chen2025ecotlite,huang2026fastthinkact}.
In contrast, \method decouples semantic reasoning from the policy's inference schedule: reasoning is triggered once observable evidence for a predicted transition has been collected, after which the updated memory is converted into a short-horizon subgoal and keyframe for a general VLA executor.

\subsection{Agentic Planning and Execution Monitoring}

A complementary line of work uses foundation models as high-level agents that plan over and invoke robot skills. Early systems use language models to select affordance-grounded skills~\cite{ahn2022saycan}, write executable policy code~\cite{liang2023cap}, generate programmatic task plans~\cite{singh2023progprompt}, or compose 3D value maps for motion planning~\cite{huang2023voxposer}, while VLM planners ground task decomposition in the current image~\cite{hu2023vila}. Recent frameworks use learned VLA policies as general executors: Agentic Robot coordinates a planner, a VLA executor, and a temporal verifier through standardized action procedures~\cite{yang2025agenticrobot}, while Gemini Robotics 1.5 uses an embodied-reasoning orchestrator to issue instructions to a VLA~\cite{gemini2025robotics15}.

Closing the resulting perception-action loop requires monitoring whether execution has succeeded, failed, or changed the task state. Inner Monologue feeds success detection and scene descriptions back to the planner as language~\cite{huang2023inner}, DoReMi detects plan-execution misalignment against language constraints~\cite{guo2024doremi}, and COME-robot replans from GPT-4V feedback during mobile manipulation~\cite{zhi2025comerobot}. REFLECT summarizes multisensory experience to explain and correct failures~\cite{liu2023reflect}, AHA trains a VLM for failure detection and reasoning~\cite{duan2025aha}, and RACER provides language guidance for failure recovery~\cite{dai2025racer}. For VLAs, Hide-and-Seek localizes failure signals for runtime monitoring~\cite{park2026hide}, while DiVeR prioritizes decision-critical states in verifier training for test-time action selection~\cite{park2026diver}.

Beyond local execution feedback, long-horizon agents increasingly maintain persistent task state across skills. Statler maintains an explicit textual world state with separate writer and reader models~\cite{yoneda2024statler}, and MindExplore couples reasoning, acting, and memory for real-time replanning~\cite{li2025mindexplore}. Goal2Skill maintains structured task memory for decomposition, verification, and recovery~\cite{liu2026goal2skill}; LoHo-Manip predicts a receding-horizon done-and-remaining plan with a visual trace~\cite{liu2026lohomanip}; and BATON stores subtask solutions and models invocation, handoff, and lookahead transitions~\cite{xu2026baton}. $\tau_0$-VLA uses execution memory and world-model-guided test-time search for subtask generation~\cite{cai2026tau0vla}, while neuro-symbolic approaches track completed steps and valid transitions through task graphs and procedural memory~\cite{chavan2026neurosymbolic}. These agents typically invoke planning, verification, or memory updates at skill or subtask boundaries or predefined checkpoints. In contrast, \method ties memory revision to predicted task progress rather than structural execution boundaries: its Status Head predicts when a task-relevant transition should occur and its execution controller localizes the corresponding evidence window, while the writer revises memory only when the observed evidence confirms the predicted transition. The resulting memory update therefore reflects an observed change in task state rather than the mere completion of an execution interval.

\section{Method}
\label{sec:method}

As illustrated in Fig.~\ref{fig:overview}, \method couples policy execution with online memory. A lightweight Status Head uses the planned actions to anticipate task-relevant transitions, an execution controller gathers visual evidence as those actions unfold, and a frozen VLM writer updates the memory from the observed outcome and turns it into a short-horizon subgoal and keyframe for the VLA policy.

\subsection{Problem Formulation}
\label{sec:problem_formulation}
We consider long-horizon robotic manipulation tasks specified by a language instruction \(\ell\), where the robot must retain task-relevant information from past observations when the current observation is insufficient. At execution step \(t\), the robot receives an observation \(o_t\) comprising front- and wrist-camera images and its proprioceptive state, including joint positions and gripper state. We maintain a fixed-capacity observation history \(\mathcal{O}_t^{\mathrm{hist}}\), defined as a set of uniformly sampled front-view frames paired with their corresponding proprioceptive states and frame indices. Sampling covers the execution observations up to the current step.

Task-relevant information is stored in a memory bank \(\mathcal{M}\). Each entry, termed a memory term, consists of a natural-language description and optional references to supporting frames. The textual description records task-relevant observations, such as completed repetitions or previously observed object states, while the supporting frames preserve associated visual details, such as object appearance and spatial relationships, for later reference. From the memory bank, we derive two policy inputs: a subgoal, expressed as a short instruction for the next stage of execution, and a keyframe, selected from observed front-view images to provide relevant visual context. The VLA policy uses these inputs together with the task instruction \(\ell\), the current images in \(o_t\), and the observation history \(\mathcal{O}_t^{\mathrm{hist}}\) to generate an action chunk.
A \emph{write opportunity} is a point at which accumulated observations support a change worth retaining; \(E\) denotes the images supplied for one memory update. Appendix~\ref{app:theory} formalizes this setting as a POMDP with a latent task state.

\subsection{Predict: Anticipating Task-Relevant Transitions}
\label{sec:status_head}

\begin{wrapfigure}{r}{0.5\textwidth}
\vspace{-1.1\baselineskip}
\begin{minipage}{\linewidth}
\begin{algorithm}[H]

\caption{Status-triggered evidence collection}
\label{alg:controller}
\small
\begin{algorithmic}[1]
\Require threshold \(\tau\), cap \(L\), cooldown \(c\)
\State \(W\gets\emptyset\), \(k\gets0\)
\For{each chunk planned at step \(t\)}
    \State \(\hat y_s\gets\mathbf{1}[p_s>\tau]\), \(\hat y_f\gets\mathbf{1}[p_f>\tau]\)
    \If{\(W\neq\emptyset\) and \(\hat y_s=0\)}
        \State discard the plan, \Call{Write}{$W$}, replan
        \State \textbf{continue}
    \ElsIf{\(W=\emptyset\), \(\hat y_s=1\), and \(k=0\)}
        \State \(W\gets\{o_t\}\)
    \ElsIf{\(W=\emptyset\) and \(k>0\)}
        \State \(k\gets k-1\)
    \EndIf
    \State execute; if \(W\neq\emptyset\), add observations to \(W\)
    \If{\(W\neq\emptyset\) and (\(\hat y_f=1\) or \(W\) spans \(L\) chunks)}
        \State \Call{Write}{$W$}
    \EndIf
\EndFor
\Statex \Call{Write}{$W$}: form \(E\) from \(W\), apply Eq.~\eqref{eq:memory_update}, then \(W\gets\emptyset\), \(k\gets c\)
\end{algorithmic}
\end{algorithm}
\end{minipage}
\vspace{-1.2\baselineskip}
\end{wrapfigure}
Most action chunks merely move the robot, so localizing an evidence window requires anticipating when execution may produce a task-relevant change, which can span several action chunks. The planned action chunk shows what the robot is about to do, and recent execution shows how the current motion has progressed. A lightweight Status Head combines the two to anticipate task-relevant transitions and their completion.

The Status Head reads the action expert's hidden features \(h^a\) for the planned chunk, taken at a sampled flow time during training and at the final flow-integration step during inference. A small context encoder summarizes the action and state changes of recent execution with an MLP and attention pooling. The summary is added to the pooled action features, followed by layer normalization and a linear layer with sigmoid outputs that give two probabilities, \(p_s\) and \(p_f\). Appendix~\ref{app:status_head} gives the exact form.

The \emph{span} probability \(p_s\) indicates whether the planned chunk overlaps a task-relevant transition, and the \emph{final-span} probability \(p_f\) indicates whether every overlapping transition ends within that chunk. A chunk in the middle of a longer transition should therefore be span-positive and final-span-negative. A prediction is positive when its probability exceeds the threshold \(\tau\).

We derive the targets from the transitions annotated in Section~\ref{sec:data_construction}. Transition \(j\) starts at action step \(a_j\) and ends at step \(b_j\), and the chunk planned at step \(t\) executes the \(n\) steps \(C_t=[t,\,t+n-1]\). Let \(\mathcal{J}_t=\{j:[a_j,b_j]\cap C_t\neq\emptyset\}\) be the transitions it overlaps. The span target \(y_s\) is 1 if the chunk overlaps any transition, and the final-span target \(y_f\) is 1 if, in addition, every overlapping transition ends by the last step of the chunk:
\begin{equation}
    y_s=\mathbf{1}\bigl[\mathcal{J}_t\neq\emptyset\bigr],\qquad
    y_f=y_s\cdot\mathbf{1}\bigl[b_j\le t+n-1\ \text{for all}\ j\in\mathcal{J}_t\bigr].
    \label{eq:status_targets}
\end{equation}
We optimize the two predictions with binary cross-entropy (BCE) and score the final-span prediction only on chunks with \(y_s=1\):
\begin{equation}
    \mathcal{L}_{\mathrm{span}}=\operatorname{BCE}(p_s,y_s),\quad \mathcal{L}_{\mathrm{final}}=y_s\operatorname{BCE}(p_f,y_f).
    \label{eq:status_losses}
\end{equation}

\subsection{Collect: Constructing Evidence Windows}
\label{sec:window}

An \emph{evidence window} \(W\) is a contiguous run of observations collected to assess a potential task-relevant change. The execution controller in Algorithm~\ref{alg:controller} sets its boundaries from the thresholded predictions \(\hat y_s=\mathbf{1}[p_s>\tau]\) and \(\hat y_f=\mathbf{1}[p_f>\tau]\): it opens a window at \(o_t\) when \(\hat y_s\) turns positive and keeps appending observations while successive chunks stay span-positive.

A positive final-span prediction indicates that the planned execution is expected to conclude the overlapping semantic transitions, so the controller closes the window once those actions have executed and their observations have been recorded. An open window also closes before a chunk with a negative span prediction, whose plan is discarded, or once it spans \(L\) chunks. At window closure, we uniformly sample recent front-view observations from the window and add the current wrist view to form the writer's visual input \(E\). After the writer returns, the controller clears the window and starts a cooldown of \(c\) chunks, and the policy replans from the current observation using the latest subgoal and keyframe. Theorem~\ref{thm:localization} shows that, with correct Status predictions and sufficiently separated transitions of at most \(L\) chunks, this controller opens exactly one window per transition and closes it within one chunk of the transition's end, and that its failure probability grows at most linearly in the per-chunk Status error.

\noindent\textbf{Why predict from planned actions.} Brief evidence makes periodic writing costly. Suppose a transition is visible for only \(\delta\) steps, as when a hidden object is briefly revealed. A writer called every \(P\) steps, at a random phase and with \(N\) frames per call, then receives no frame of this interval with probability at least \(1-N\delta/P\), however capable the writer is. Theorem~\ref{thm:periodic} turns this into a cost: to keep its error low, a periodic schedule needs a number of writer calls that grows with the episode length \(T\). The Status-triggered controller instead needs one call per transition, independently of \(T\).

\subsection{Write and Read: Updating Memory and Guiding Actions}
\label{sec:writer}

Once the visual evidence \(E\) is assembled, we invoke a frozen VLM as the memory writer to update the memory bank \(\mathcal{M}\), generate the next subgoal, and select a keyframe. Before execution, the writer initializes \(\mathcal{M}\) from the first observation; if the task provides a demonstration video, it first processes the video in fixed-length segments. Every later update follows an evidence window. In our online setting, the writer is a commercial VLM chosen to balance reasoning quality and response latency; on RoboMME, each test episode uses GPT-6 Astra~\cite{openai2026gpt6astra}, Gemini 3.7 Flash~\cite{google2026gemini37flash}, or Gemini 3 Flash.

Given the task instruction \(\ell\), the current memory bank \(\mathcal{M}\), and the visual evidence \(E\), the writer determines which memory terms to retain, add, revise, or remove. It then reasons over the updated memory bank and visual context to generate a subgoal and select a keyframe:
\begin{equation}
    \bigl(\mathcal{M},\text{subgoal},\text{keyframe}\bigr)\xleftarrow{\text{update}}\operatorname{VLM}\!\left(\ell,\mathcal{M},E\right).
    \label{eq:memory_update}
\end{equation}
The keyframe is specified by a frame index, which is then used to retrieve the corresponding stored image.
The writer retains memory terms that remain relevant to the task and revises them when the evidence supports a new outcome.
For example, observations showing completion of a pick-and-place cycle can justify incrementing the stored repetition count.
If the evidence supports no change, the writer leaves the memory bank unchanged. Either policy input may be empty. Each output is validated and may cite only frames supplied in the current call or retained from earlier calls. An invalid output leaves the memory bank unchanged and clears both policy inputs.

The policy receives the subgoal appended to the instruction and the selected keyframe, which shares the policy's visual encoder and is encoded like the frame history, with its state and position information. The next action chunk \(A_t\) is thus drawn as
\begin{equation}
    A_t\sim\pi_\theta\bigl(\cdot\mid \ell\oplus\text{subgoal},\ o_t,\ \mathcal{O}_t^{\mathrm{hist}},\ \text{keyframe}\bigr),
    \label{eq:policy}
\end{equation}
where \(\oplus\) appends the subgoal to the instruction.

\subsection{Training Objective}
\label{sec:training_objective}

We train the action policy and Status Head with the combined objective
\begin{equation}
    \mathcal{L}=\mathcal{L}_{\mathrm{action}}+\lambda_{\mathrm{span}}\mathcal{L}_{\mathrm{span}}+\lambda_{\mathrm{final}}\mathcal{L}_{\mathrm{final}}.
    \label{eq:training_loss}
\end{equation}
Here, \(\mathcal{L}_{\mathrm{action}}\) is the \(\pi_{0.5}\)~\cite{black2025pi05} flow-matching action loss~\cite{lipman2023flowmatching}, and \(\lambda_{\mathrm{span}}\) and \(\lambda_{\mathrm{final}}\) weight the two Status losses defined in Eq.~\ref{eq:status_losses}. We stop the gradients of the Status losses at \(h^a\), so they optimize only the head and its action execution-context encoder. The action policy is optimized by \(\mathcal{L}_{\mathrm{action}}\), and the multimodal writer remains frozen.

\section{Experiments}
\label{sec:experiments}

\subsection{Experimental Setup}
\label{sec:data_construction}

\begin{table*}[!t]
\color{black}
\centering
\caption{\textbf{RoboMME task success (\%).} AVG is the mean over 16 tasks. Red boxes mark the best model score per column, \familybest{boldface} the second. Baselines follow their original protocols. Sources: RoboMME~\cite{dai2026robomme} for the $\pi_{0.5}$ rows, SAM2Act+, and MemER; the official leaderboard for DP-Unet; the official adaptation for MemoryVLA; its paper for T$^2$Mem, which pools three seeds.}
\label{tab:robomme_main}
\setlength{\tabcolsep}{2.0pt}
\renewcommand{\arraystretch}{1.04}
\resizebox{\textwidth}{!}{%
\begin{tabular}{ll cccc|cccc|cccc|cccc|c}
\toprule
\multicolumn{2}{l}{\multirow{2}{*}{\textbf{Method}}} & \multicolumn{4}{c|}{\textbf{\texttt{Counting}}} & \multicolumn{4}{c|}{\textbf{\texttt{Permanence}}} & \multicolumn{4}{c|}{\textbf{\texttt{Reference}}} & \multicolumn{4}{c|}{\textbf{\texttt{Imitation}}} & \multirow{2}{*}{\textbf{\texttt{AVG}}} \\
\cmidrule(lr){3-6}\cmidrule(lr){7-10}\cmidrule(lr){11-14}\cmidrule(lr){15-18}
& & \shortstack{Bin\\Fill} & \shortstack{Pick\\Xtimes} & \shortstack{Swing\\Xtimes} & \shortstack{Stop\\Cube} & \shortstack{Video\\Umsk} & \shortstack{Button\\Umsk} & \shortstack{Video\\UmskS} & \shortstack{Button\\UmskS} & \shortstack{Pick\\HighL} & \shortstack{Video\\Repick} & \shortstack{Video\\PlcBtn} & \shortstack{Video\\PlcOrd} & \shortstack{Move\\Cube} & \shortstack{Insert\\Peg} & \shortstack{Pattern\\Lock} & \shortstack{Route\\Stick} & \\
\midrule
\multicolumn{2}{l}{\textsc{Human Performance}} &96.00&100.0&80.00&78.00&90.00&92.00&92.00&90.00 &92.00&92.00&98.00&90.00&90.00&98.00&84.00&86.00&90.50 \\

\midrule
\multicolumn{2}{l}{DP-Unet~\cite{chi2023diffusion}} &30.67&5.33&6.67&0.00&14.00&4.00&4.00&0.00 &0.00&0.00&22.00&4.33&8.00&0.00&3.33&10.00&7.02 \\

\rowcolor{rowgray}\multicolumn{2}{l}{MemoryVLA~\cite{shi2026memoryvla}} &10.00&17.33&1.33&0.00&16.00&8.00&4.67&4.67 &7.33&0.00&13.33&4.00&14.00&0.00&12.00&1.33&7.13 \\
\multicolumn{2}{l}{$\pi_{0.5}$~\cite{black2025pi05}} &30.00&42.89&35.56&6.67&20.44&22.22&18.67&6.67 &11.33&0.44&31.11&25.78&26.00&1.56&2.89&4.67&17.93 \\
\rowcolor{rowgray}\multicolumn{2}{l}{$\pi_{0.5}$~\cite{black2025pi05} w/ past actions} &26.67&58.33&26.67&4.67&30.67&23.67&20.67&16.00 &12.33&8.67&24.00&18.67&34.00&1.00&4.00&5.67&19.73 \\
\multicolumn{2}{l}{SAM2Act+~\cite{fang2025sam2act}} &40.00&76.00&25.33&0.00&27.33&32.00&18.00&\familybest{26.67} &17.33&5.33&24.67&20.00&29.33&0.00&0.00&0.00&21.37 \\
\rowcolor{rowgray}\multicolumn{2}{l}{$\pi_{0.5}$~\cite{black2025pi05} w/ frame history} &41.22&72.00&73.67&\familybest{13.67}&26.89&30.22&20.89&15.22 &17.67&15.22&30.00&20.89&77.22&1.22&15.22&19.67&30.68 \\
\multicolumn{2}{l}{MemER~\cite{sridhar2026memer}} &56.67&\familybest{79.33}&59.33&0.00 &81.33&\overallbest{72.00}&\familybest{38.00}&21.33 &\familybest{70.67}&25.33&30.00&26.00 &\overallbest{82.67}&6.67&16.67&12.00 &42.38 \\
\rowcolor{rowgray}\multicolumn{2}{l}{T$^2$Mem~\cite{liu2026t2mem}} &\familybest{60.67}&\overallbest{91.33}&\overallbest{90.67}&\overallbest{70.00} &\familybest{88.00}&59.33&29.33&20.00 &50.67&\familybest{38.67}&\familybest{35.33}&\familybest{30.00} &\familybest{80.67}&\overallbest{36.00}&\familybest{50.00}&\overallbest{78.67} &\familybest{56.83} \\
\midrule
\rowcolor{blue!6}\multicolumn{2}{l}{\textbf{\method}} &\overallbest{64.00}&64.00&\familybest{78.00}&10.00 &\overallbest{90.00}&\familybest{70.00}&\overallbest{90.00}&\overallbest{42.00} &\overallbest{84.00}&\overallbest{44.00}&\overallbest{70.00}&\overallbest{40.00} &78.00&\familybest{16.00}&\overallbest{72.00}&\familybest{50.00} &\overallbest{60.13} \\
\bottomrule
\end{tabular}}
\end{table*}

\noindent \textbf{Simulation setup.} \emph{1) Dataset.} We evaluate \method{} on RoboMME~\cite{dai2026robomme}, which contains 16 memory-dependent manipulation tasks covering Counting, Permanence, Reference, and Imitation. We train on 1,600 demonstration trajectories, with separate training and evaluation episodes. We use Qwen3.6-27B~\cite{qwen2026qwen36} and Gemini 3.1 Pro~\cite{google2026gemini31pro} to annotate task-relevant transition intervals for Status Head supervision, while a frozen GPT-6 Astra~\cite{openai2026gpt6astra} writer generates subgoals and selects keyframes from observed trajectory prefixes for memory-conditioned policy training. \noindent \emph{2) Baselines.} We compare with DP-Unet~\cite{chi2023diffusion}, the U-Net variant of Diffusion Policy~\cite{chi2023diffusion}; $\pi_{0.5}$~\cite{black2025pi05}, our VLA backbone; and $\pi_{0.5}$~\cite{black2025pi05} with past actions. We also compare with SAM2Act+~\cite{fang2025sam2act}, MemER~\cite{sridhar2026memer}, MemoryVLA~\cite{shi2026memoryvla}, and T$^2$Mem~\cite{liu2026t2mem}, which use visual memory, experience retrieval, perceptual-cognitive memory, and test-time-trained parametric memory, respectively. \noindent \emph{3) Evaluation protocol.} We evaluate 50 test episodes per task with evaluation seed 7. We report the mean success rate across the 16 tasks and use the same result in the component and inference-time ablation tables.

\noindent \textbf{Real-world setup.} We evaluate \method{} on a \textbf{Franka Research~3} across four manipulation tasks. We fine-tune $\pi_{0.5}$~\cite{black2025pi05} with LoRA~\cite{hu2022lora} using 50 human teleoperation demonstrations per task. We compare $\pi_{0.5}$~\cite{black2025pi05}, $\pi_{0.5}$~\cite{black2025pi05} with frame history, and \method{}, with 10 trials per method and task. The tasks are: (1) \emph{Stack Cubes}, placing the red cube on the blue cube so that the stack remains stable after the gripper releases it; (2) \emph{Repeat Order}, reproducing the complete demonstrated button-press sequence in the same order; (3) \emph{Shuffle}, watching a human hide a cube under a cup and shuffle the cups, then pressing the button beside the cup containing the cube; and (4) \emph{Pick 3 Times}, completing three separate pick-and-place cycles with the same cube, each ending with a stable placement on a plate. Stack Cubes tests spatial placement. The other tasks test sequence memory, tracking an occluded object, and counting completed placements, respectively.

\noindent \textbf{Implementation details.} On RoboMME, we follow the training setup of $\pi_{0.5}$~\cite{black2025pi05} with frame history and train for 60k steps. The policy uses 32 uniformly sampled front-view images as frame history, alongside the writer's subgoal and selected keyframe. The writer updates the memory bank online and uses it to guide subgoal generation and keyframe selection. During training, we apply random dropout to the entire subgoal with probability 0.15 so that the policy also relies on the instruction and visual inputs. For Status Head supervision, we set $\lambda_{\mathrm{span}}=1.0$ and $\lambda_{\mathrm{final}}=0.5$. The controller uses chunks of $n=16$ steps, $\tau=0.5$, a cap of $L=3$ chunks, and a cooldown of $c=1$ chunk, or $c=0$ on ButtonUnmask, whose reveal and cover events are adjacent.

\subsection{Quantitative Results}

As shown in Table~\ref{tab:robomme_main}, \method{} achieves 60.13\% mean success on RoboMME, compared with 56.83\% for the strongest prior method, T$^2$Mem~\cite{liu2026t2mem}, and 42.38\% for MemER~\cite{sridhar2026memer}, with the highest model score on 9 of the 16 tasks.
\method{}'s advantage concentrates on the suites that require recalling an event after its cue has left the view. It achieves 73.00\% mean success on Permanence and 59.50\% on Reference, compared with 49.17\% and 38.67\% for T$^2$Mem~\cite{liu2026t2mem}. On VideoUnmaskSwap, it reaches 90.00\%, compared with 38.00\% for MemER~\cite{sridhar2026memer} and 29.33\% for T$^2$Mem. This task requires remembering which object is under each container after the containers swap positions. The memory bank records these associations for later subgoal generation, helping the policy select the correct target when the object is no longer visible. On PatternLock, which requires following a demonstrated order while tracking completed segments, \method{} reaches 72.00\%, compared with 50.00\% for T$^2$Mem and 16.67\% for MemER. The memory bank stores progress to guide the next subgoal, and a selected demonstration frame provides visual details for executing that segment.

\subsection{Results on Additional Memory Benchmarks}
\label{sec:cross_benchmark}

To test whether \method{} transfers beyond RoboMME, we train and evaluate it separately on RMBench~\cite{chen2026rmbench} and RoboMemArena~\cite{lei2026robomemarena}, using the same architecture and memory pipeline as on RoboMME. Appendix~\ref{app:cross_benchmark} details the training data, annotation, and evaluation protocol for each benchmark.

\noindent\textbf{RMBench.} RMBench evaluates nine memory-dependent dual-arm tasks built on RoboTwin~2.0, grouped by task memory complexity into M(1) and M(n). We follow its protocol with 100 rollouts per task. As shown in Table~\ref{tab:rmbench}, \method{} achieves 76.2\% average success, compared with 67.8\% for EventVLA~\cite{yang2026eventvla} with visual anchors only, 42.0\% for Mem-0, the policy proposed with the benchmark, and 19.4\% for MemoryVLA~\cite{shi2026memoryvla}. It achieves the highest success on 7 of the 9 tasks and exceeds Mem-0 by 74 and 82 points on Swap T and Blocks Ranking.

\begin{table}[t]
\centering
\color{black}
\caption{\textbf{RMBench task success (\%).} Baselines are from RMBench~\cite{chen2026rmbench} and trained on 50 demonstrations per task; Mem-0 is its proposed policy. For EventVLA~\cite{yang2026eventvla}, per-task results are available only for its visual-anchor variant (VA). Red boxes mark the best score per column, \familybest{boldface} the second.}
\label{tab:rmbench}
\scriptsize
\setlength{\tabcolsep}{2pt}
\renewcommand{\arraystretch}{1.08}
\begin{tabular}{l cccccc|ccccc|c}
\toprule
\multirow{2}{*}{\textbf{Method}} & \multicolumn{6}{c|}{\textbf{\texttt{M(1)}}} & \multicolumn{5}{c|}{\textbf{\texttt{M(n)}}} & \multirow{2}{*}{\textbf{\texttt{AVG}}}\\
\cmidrule(lr){2-7}\cmidrule(lr){8-12}
& \shortstack{Observe\\Pick Up} & \shortstack{Rearrange\\Blocks} & \shortstack{Put Back\\Block} & \shortstack{Swap\\Blocks} & \shortstack{Swap\\T} & Avg. & \shortstack{Battery\\Try} & \shortstack{Blocks\\Ranking} & \shortstack{Cover\\Blocks} & \shortstack{Press\\Button} & Avg. & \\
\midrule
\rowcolor{rowgray}DP~\cite{chi2023diffusion} & 1 & 0 & 0 & 11 & 20 & 6.4 & 10 & 10 & 0 & 0 & 5.0 & 5.8\\
ACT~\cite{zhao2023act} & 1 & 29 & 0 & 2 & 2 & 6.8 & 19 & 0 & 0 & 0 & 4.8 & 5.9\\
\rowcolor{rowgray}$\pi_{0.5}$~\cite{black2025pi05} & 9 & 13 & 11 & 24 & 15 & 14.4 & 16 & 6 & 0 & 0 & 5.5 & 10.4\\
X-VLA~\cite{zheng2025xvla} & 9 & 13 & 18 & 16 & 3 & 11.8 & 26 & 1 & 2 & 0 & 7.3 & 9.8\\
\rowcolor{rowgray}QwenOFT & 0 & 0 & 0 & 0 & 0 & 0.0 & 14 & 37 & 0 & 0 & 12.8 & 5.7\\
MemER~\cite{sridhar2026memer} & 7 & 17 & 0 & 14 & 7 & 9.0 & 27 & 0 & 6 & 0 & 8.3 & 8.7\\
\rowcolor{rowgray}MemoryVLA~\cite{shi2026memoryvla} & 0 & 22 & 50 & 17 & 9 & 19.6 & 25 & 12 & 40 & 0 & 19.3 & 19.4\\
Mem-0~\cite{chen2026rmbench} & 4 & 89 & 90 & 67 & 14 & 52.8 & 28 & 18 & 68 & 0 & 28.5 & 42.0\\
\rowcolor{rowgray}EventVLA (VA)~\cite{yang2026eventvla} & \familybest{21} & \familybest{96} & \familybest{95} & \familybest{96} & \familybest{87} & \familybest{79.0} & \familybest{35} & \familybest{81} & \overallbest{97} & \overallbest{3} & \familybest{54.0} & \familybest{67.8}\\
\midrule
\rowcolor{blue!6}\textbf{\method} & \overallbest{29} & \overallbest{98} & \overallbest{100} & \overallbest{100} & \overallbest{88} & \overallbest{83.0} & \overallbest{90} & \overallbest{100} & \familybest{81} & 0 & \overallbest{67.8} & \overallbest{76.2}\\
\bottomrule
\vspace{-10pt}
\end{tabular}
\end{table}

\noindent\textbf{RoboMemArena.} RoboMemArena contains 26 tasks in four categories: Transferring, Occlusion, Counting, and Sequence. We evaluate 1,326 episodes and report the task success rate (TSR) and cumulative success rate (CSR). As shown in Table~\ref{tab:robomemarena}, \method{} attains 43.5\% TSR and 61.8\% CSR. It exceeds PrediMem, the method proposed with the benchmark, at 38.5\% and 55.2\%, and MemER~\cite{sridhar2026memer} at 27.3\% and 49.1\%. It also exceeds TraceFlow~\cite{zhang2026traceflow}, which guides a frozen PrediMem policy with retrieved success and failure traces and reaches 35.0\% and 55.0\% under the same 1,326-episode protocol. The gain is largest on Transferring, where TSR rises from 22.5\% for PrediMem to 52.9\%, and on Sequence, where it rises from 72.5\% to 90.7\%.

\begin{table}[t]
\centering
\color{black}
\caption{\textbf{RoboMemArena results (\%).} TSR: all verification stages succeed; CSR: fraction of stages completed; task counts in parentheses. Baselines are from RoboMemArena~\cite{lei2026robomemarena}, whose method is PrediMem; TraceFlow~\cite{zhang2026traceflow} reports only 26-task averages. Red boxes mark the best average, \familybest{boldface} the second.}
\label{tab:robomemarena}
\scriptsize
\setlength{\tabcolsep}{4pt}
\renewcommand{\arraystretch}{1.08}
\begin{tabular}{l cc|cc|cc|cc|cc}
\toprule
\multirow{2}{*}{\textbf{Method}} & \multicolumn{2}{c|}{\textbf{Transferring (4)}} & \multicolumn{2}{c|}{\textbf{Occlusion (11)}} & \multicolumn{2}{c|}{\textbf{Counting (7)}} & \multicolumn{2}{c|}{\textbf{Sequence (4)}} & \multicolumn{2}{c}{\textbf{Average}}\\
& TSR & CSR & TSR & CSR & TSR & CSR & TSR & CSR & TSR & CSR\\
\midrule
$\pi_{0.5}$~\cite{black2025pi05} & 20.0 & 42.8 & 12.7 & 17.2 & 14.3 & 50.9 & 60.0 & 71.6 & 21.5 & 38.7\\
MemoryVLA~\cite{shi2026memoryvla} & 15.0 & 37.2 & 7.3 & 13.1 & 14.3 & 55.1 & 37.5 & 65.2 & 15.0 & 35.3\\
\rowcolor{rowgray}HiF-VLA~\cite{lin2026hifvla} & 17.5 & 38.9 & 12.7 & 27.1 & 8.6 & 45.9 & 42.5 & 70.2 & 16.9 & 39.8\\

\rowcolor{rowgray}MemER~\cite{sridhar2026memer} & 20.0 & 36.1 & 16.4 & 33.2 & 27.1 & 65.1 & 65.0 & 79.1 & 27.3 & 49.1\\
\rowcolor{rowgray}TraceFlow~\cite{zhang2026traceflow} & -- & -- & -- & -- & -- & -- & -- & -- & 35.0 & 55.0\\
PrediMem~\cite{lei2026robomemarena} & 22.5 & 45.2 & 27.3 & 38.4 & 45.7 & 69.3 & 72.5 & 89.5 & \familybest{38.5} & \familybest{55.2}\\
\midrule
\rowcolor{blue!6}\textbf{\method} & 52.9 & 66.5 & 15.9 & 37.0 & 54.6 & 78.9 & 90.7 & 95.3 & \overallbest{43.5} & \overallbest{61.8}\\
\bottomrule
\end{tabular}
\end{table}

\subsection{Qualitative Results}
\begin{figure}[t]
\centering
\includegraphics[width=\textwidth]{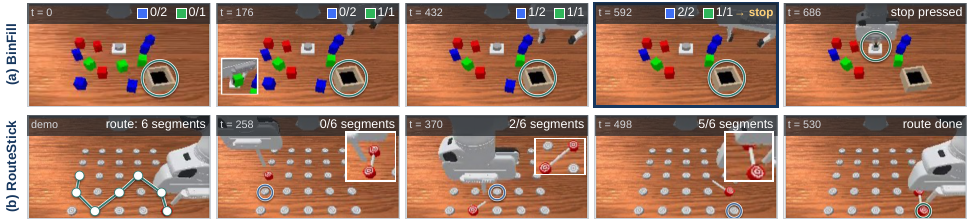}
\caption{\textbf{Memory-guided execution.} Bands show the time step and memory. (a) BinFill: with the bin contents hidden, the robot stops at the outlined frame, once the per-color counts are complete. (b) RouteStick: thumbnails are the keyframes for each subgoal.}
\label{fig:qualitative}
\end{figure}

Figure~\ref{fig:qualitative} shows how memory guides the next subgoal when the current view no longer reveals the task history. In (a), the memory retains color-specific counts even when the bin contents are occluded. After two blue transfers and one green transfer are recorded, the subgoal changes from collecting cubes to pressing stop. In (b), the memory bank stores the demonstrated seven-node route and tracks progress through its six segments. The writer selects demonstration keyframes to accompany the subgoal for the next segment.

\subsection{Ablation Studies}
\label{sec:closed_loop_ablation}

\begin{figure}[!h]
\centering
\includegraphics{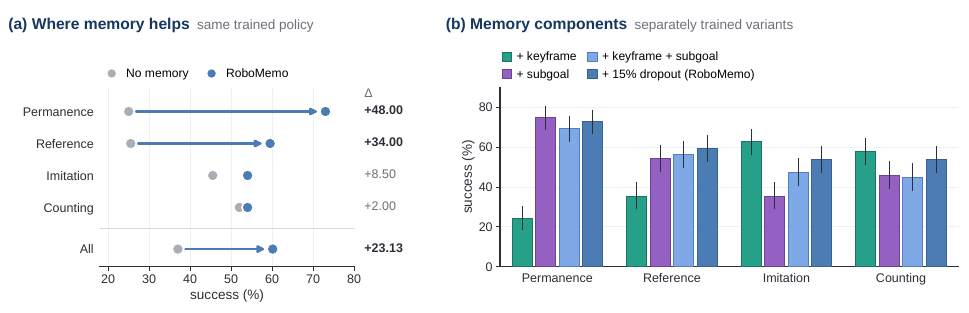}
\caption{\textbf{Where memory helps.} (a) Per-suite success of the same policy without memory and with \method{}. (b) Per-suite success of the memory variants in Table~\ref{tab:writer_recovery_variants}.}
\label{fig:analysis}
\end{figure}

\noindent
\begin{minipage}[t]{0.52\textwidth}
\vspace{0pt}
\textbf{Memory components.} We compare separately trained memory variants with the same frame history (Table~\ref{tab:writer_recovery_variants}). Subgoals alone achieve 52.75\% success, compared with 45.13\% for keyframes alone; combining them reaches 54.63\%. The two inputs play complementary roles, as their per-suite profiles in Fig.~\ref{fig:analysis}(b) show: subgoals specify the next action, while keyframes provide visual details for execution. Adding 15\% subgoal dropout further raises success to 60.13\%.
\end{minipage}\hfill%
\begin{minipage}[t]{0.45\textwidth}
\vspace{0pt}
\captionsetup{type=table}
\centering
\color{black}
\footnotesize
\setlength{\tabcolsep}{5pt}
\renewcommand{\arraystretch}{1.2}
\begin{threeparttable}
\caption{\textbf{Ablation on memory components.}}
\label{tab:writer_recovery_variants}
\begin{tabularx}{\linewidth}{Xrr}
\toprule
Configuration & SR (\%) $\uparrow$ & $\Delta$ (\%)\\
\midrule
$\pi_{0.5}$~\cite{black2025pi05} & 17.93 & ---\\
\midrule
\quad + keyframe & 45.13 & \textcolor{green!45!black}{+27.20}\\
\quad + subgoal & 52.75 & \textcolor{green!45!black}{+34.82}\\
\quad + keyframe + subgoal & 54.63 & \textcolor{green!45!black}{+36.70}\\
\rowcolor{blue!6}\qquad + 15\% dropout (\method{}) & \textbf{60.13} & \textcolor{green!45!black}{+42.20}\\
\bottomrule
\end{tabularx}
\end{threeparttable}
\end{minipage}

\begin{table}[!h]
\centering
\color{black}
\footnotesize
\setlength{\tabcolsep}{3pt}
\renewcommand{\arraystretch}{1.2}
\begin{minipage}[t]{0.31\textwidth}
\vspace{0pt}
\centering
\begin{threeparttable}
\caption{\textbf{Ablation on\\memory update frequency.}}
\label{tab:status_writer_ablation}
\begin{tabularx}{\linewidth}{Xrr}
\toprule
Method & SR (\%) $\uparrow$ & $\Delta$ (\%)\\
\midrule
Periodic & 41.83 & \textcolor{resultred}{$-$18.30}\\
\rowcolor{blue!6}\mbox{Semantic-guided} & \textbf{60.13} & ---\\
\bottomrule
\end{tabularx}
\end{threeparttable}
\end{minipage}\hfill%
\begin{minipage}[t]{0.31\textwidth}
\vspace{0pt}
\centering
\begin{threeparttable}
\caption{\textbf{Ablation on\\keyframe quality.}}
\label{tab:keyframe_quality}
\begin{tabularx}{\linewidth}{Xrr}
\toprule
Keyframe & SR (\%) $\uparrow$ & $\Delta$ (\%)\\
\midrule
Gaussian noise & 47.05 & \textcolor{resultred}{$-$13.08} \\
History frame & 49.67 & \textcolor{resultred}{$-$10.46}\\
\rowcolor{blue!6}\mbox{Semantic-guided} & \textbf{60.13} & ---\\
\bottomrule
\end{tabularx}
\end{threeparttable}
\end{minipage}\hfill%
\begin{minipage}[t]{0.33\textwidth}
\vspace{0pt}
\centering
\begin{threeparttable}
\caption{\textbf{Ablation on\\online memory cost.}}
\label{tab:efficiency}
\begin{tabularx}{\linewidth}{Xrr}
\toprule
Condition & Writer calls & Latency (s)\\
\midrule
Periodic updates & 16.66 & 61.79\\
\rowcolor{blue!6}Semantic-guided & 4.19 & 16.36\\
\bottomrule
\end{tabularx}
\end{threeparttable}
\end{minipage}
\end{table}

\noindent \textbf{Memory update methods.}  We compare periodic and semantic-guided memory updates (Table~\ref{tab:status_writer_ablation}).
The Periodic, Gaussian-noise, and history-frame rows in Tables~\ref{tab:status_writer_ablation}--\ref{tab:efficiency} are evaluated on a 32-episode subset.
Periodic updates reach 41.83\% success: their fixed schedule is blind to task progress and can miss task-relevant changes.
Semantic-guided updates reach 60.13\%, consistent with Theorem~\ref{thm:periodic}: a periodic schedule misses brief evidence with a probability that no writer can reduce unless its number of calls grows with the episode length.

\noindent\textbf{Keyframe quality.} We examine the value of selecting visual evidence for the current task stage by varying the input to the additional keyframe slot (Table~\ref{tab:keyframe_quality}). Replacing the keyframe with Gaussian noise gives 47.05\% success, and an evenly sampled history frame gives 49.67\%; neither is chosen to show the object or state relevant to the current subgoal. Our writer-selected keyframe reaches 60.13\%, indicating that selecting visual evidence for the current task stage helps the policy turn subgoal guidance into actions.

\noindent\textbf{Efficiency.} We measure the cost of transition prediction and memory writing (Table~\ref{tab:efficiency}). By reusing policy features, the Status Head increases policy query time from 97.21 to 97.44\,ms on NVIDIA A100 40G GPUs, an overhead of only 0.24\%. During execution, periodic updates and our method average 16.66 and 4.19 calls per episode, with mean overhead times of 61.79 and 16.36\,s, respectively.

\noindent\textbf{Where memory helps.} Fig.~\ref{fig:analysis}(a) evaluates the same trained policy with and without memory. Memory raises success on Permanence from 25.00\% to 73.00\% and on Reference from 25.50\% to 59.50\%, and overall from 37.00\% to 60.13\%. Counting and Imitation, which already reach 52.00\% and 45.50\% with the 32-frame history alone, both rise to 54.00\%.

\noindent\textbf{Component profiles.} Fig.~\ref{fig:analysis}(b) breaks down the variants of Table~\ref{tab:writer_recovery_variants} by suite. Keyframes alone are strongest on Imitation and Counting, at 63.00\% and 58.00\%, and subgoals alone on Permanence, at 75.00\%. \method{}, which combines both with subgoal dropout, has the highest overall success and is the only variant above 50\% on every suite.

\subsection{Real-Robot Evaluation}
\label{sec:real_robot}

\begin{table*}[!h]
\centering
\color{black}
\caption{\textbf{Real-robot evaluation.} Left: Franka Research~3 setup; center: the four tasks; right: successes out of 10 trials, Avg.\ in \%. Bold marks the best per row.}
\label{tab:real_robot}
\small
\setlength{\tabcolsep}{3pt}
\renewcommand{\arraystretch}{1.08}

\begin{minipage}[c]{0.24\textwidth}
\centering
\includegraphics[width=\linewidth]{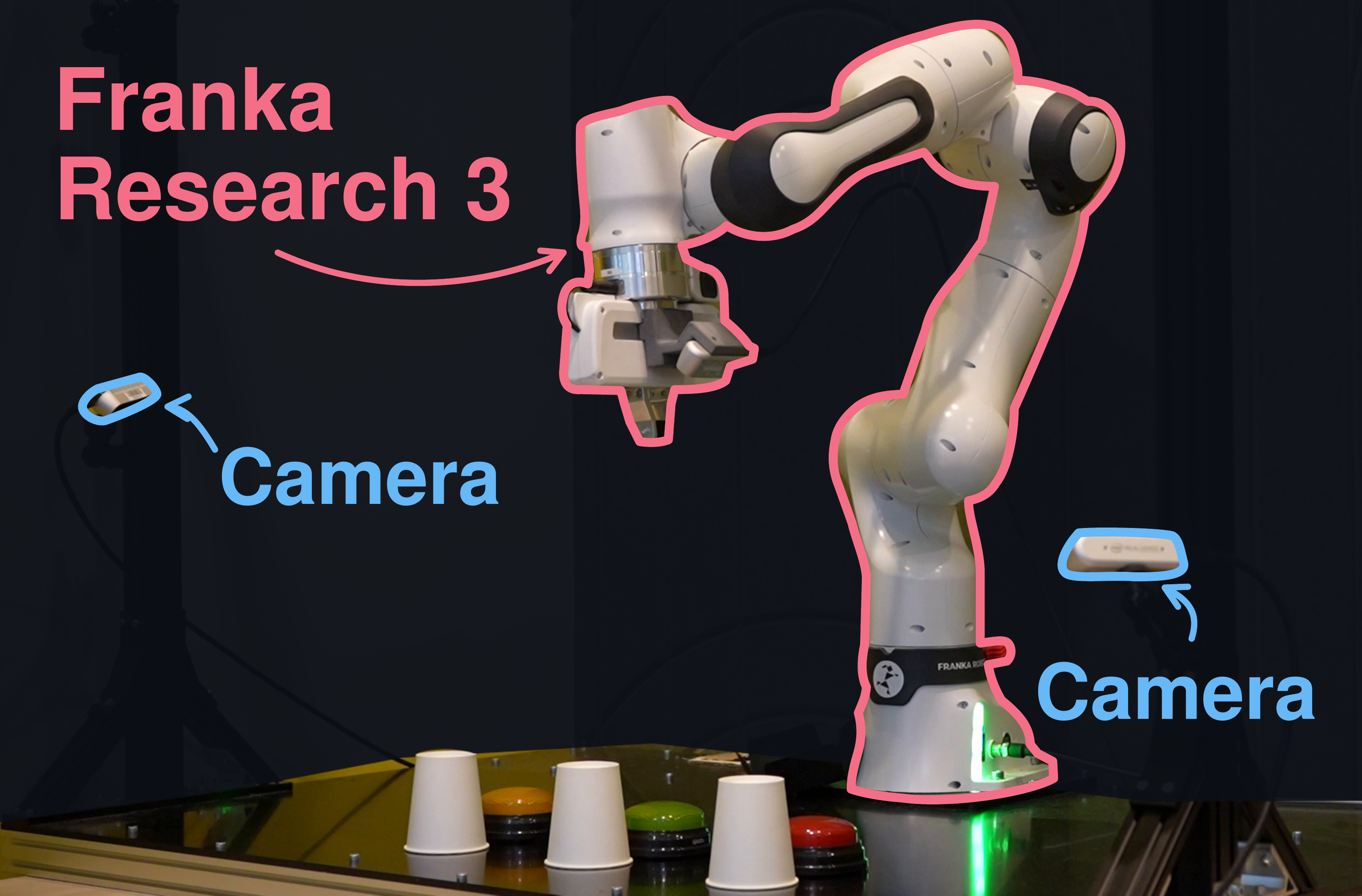}
\par\vspace{2pt}
{\footnotesize\textbf{Franka Research~3}}
\end{minipage}
\hfill
\begin{minipage}[c]{0.37\textwidth}
\centering
\begin{tabular}{@{}c@{\hspace{3pt}}c@{}}
\includegraphics[width=0.48\linewidth]{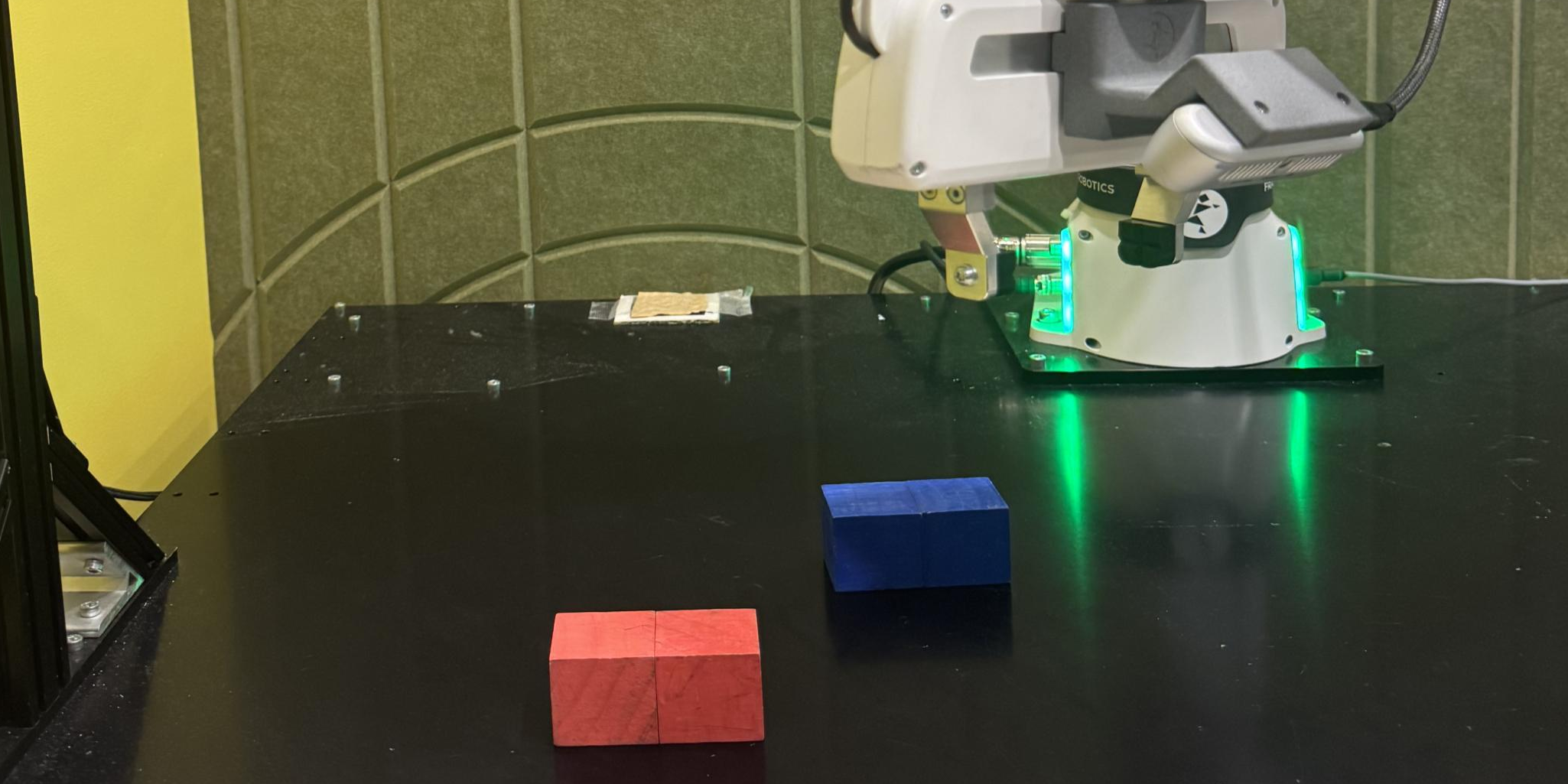} & \includegraphics[width=0.48\linewidth]{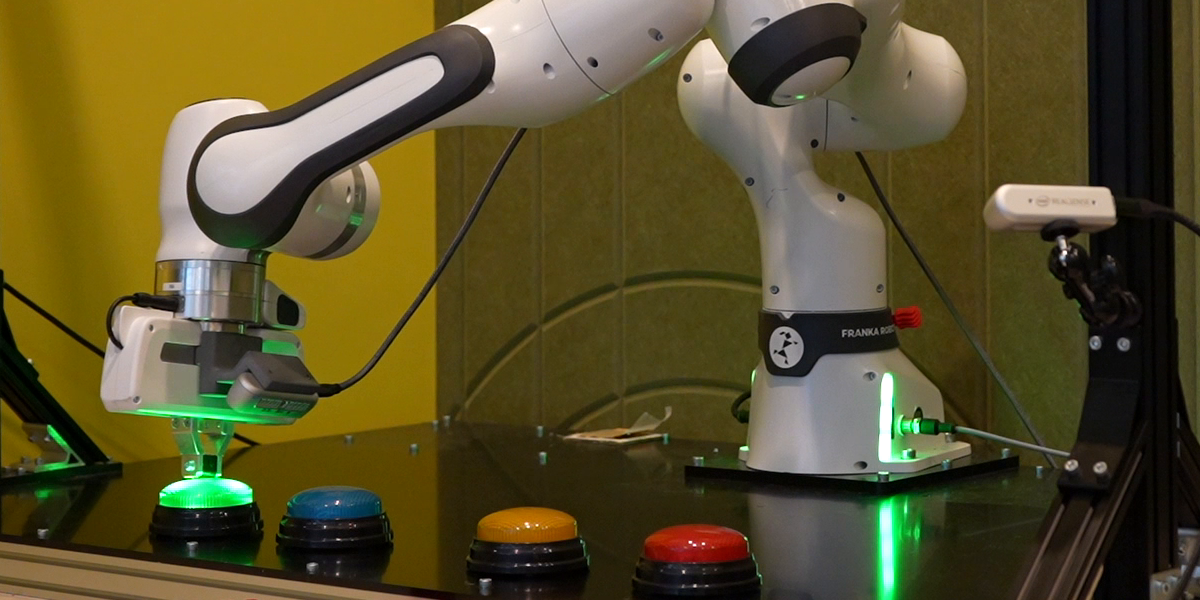}\\
{\footnotesize\textbf{Stack Cubes}} & {\footnotesize\textbf{Repeat Order}}\\[4pt]
\includegraphics[width=0.48\linewidth]{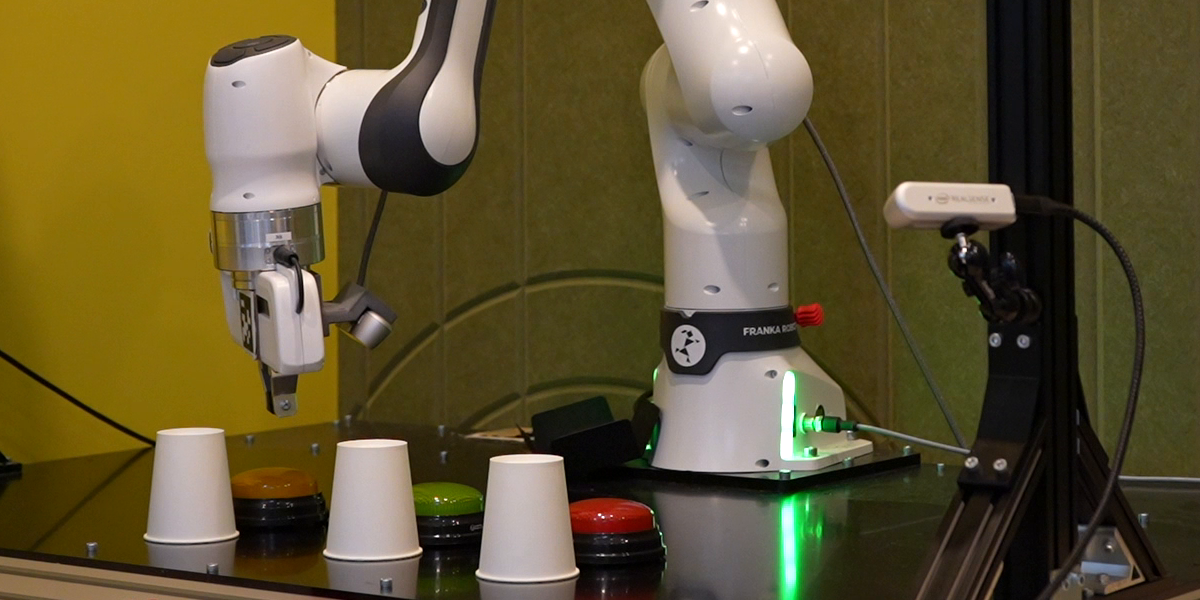} & \includegraphics[width=0.48\linewidth]{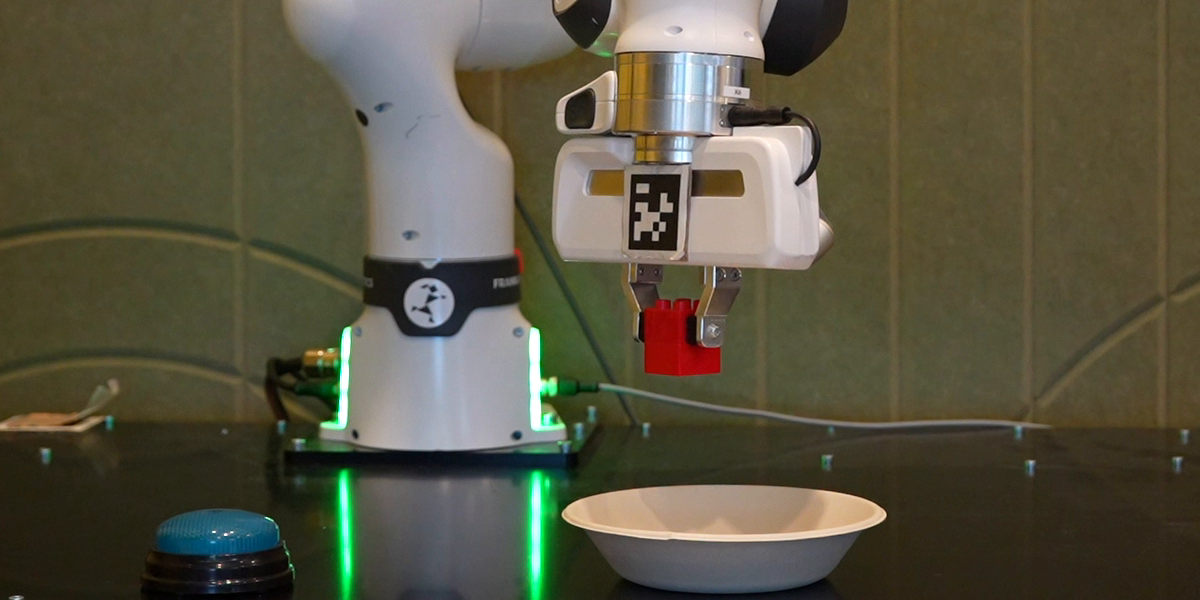}\\
{\footnotesize\textbf{Shuffle}} & {\footnotesize\textbf{Pick 3 Times}}
\end{tabular}
\end{minipage}
\hfill
\begin{minipage}[c]{0.35\textwidth}
\centering
\scriptsize
\begin{tabular}{@{}lccc@{}}
\toprule
\multicolumn{4}{c}{\textbf{Successes / trials}~$\uparrow$}\\
\textbf{Task} & $\boldsymbol{\pi}_{0.5}$~\cite{black2025pi05} & \textbf{Frame History} & \cellcolor{blue!6}\textbf{\method}\\
\midrule
Stack Cubes & 4/10 & \textbf{6/10} & \cellcolor{blue!6}5/10\\
Repeat Order & 1/10 & 4/10 & \cellcolor{blue!6}\textbf{5/10}\\
Shuffle & 1/10 & 3/10 & \cellcolor{blue!6}\textbf{4/10}\\
Pick 3 Times & 0/10 & 1/10 & \cellcolor{blue!6}\textbf{3/10}\\
\midrule
\textbf{Avg. (\%)} & 15.0 & 35.0 & \cellcolor{blue!6}\textbf{42.5}\\
\bottomrule
\end{tabular}
\end{minipage}
\end{table*}

As shown in Table~\ref{tab:real_robot}, \method{} achieves 42.5\% macro-average success, compared with 15.0\% for $\pi_{0.5}$~\cite{black2025pi05} and 35.0\% for the frame history method. On all three tasks requiring memory, \method{} achieves higher success than the frame history method: 5/10 versus 4/10 on Repeat Order, 4/10 versus 3/10 on Shuffle, and 3/10 versus 1/10 on Pick 3 Times, covering sequence, occlusion, and counting memory.
Stack Cubes serves as a control that needs no memory: \method{} succeeds in 5/10 trials, on par with 4/10 for $\pi_{0.5}$ and 6/10 for the frame history method. The memory pathway thus brings its gains on memory tasks without costing spatial manipulation skill.

\section{Conclusion}
\label{sec:conclusion}

We presented \method{}, a framework for semantic-guided online memory maintenance and utilization in long-horizon VLA policies. It builds on the view that most actions merely move the robot, and only the few that cause a task-relevant change warrant a memory update. A lightweight Status Head anticipates such changes from the planned action chunk and recent execution, an execution controller collects visual evidence as the actions unfold, and a frozen VLM writer turns the observed outcome into memory, a subgoal, and a keyframe that guide subsequent actions. With one architecture and memory pipeline, \method{} achieves \textbf{60.13\%} success on RoboMME, compared with 56.83\% for the strongest prior method, and reaches \textbf{76.2\%} on RMBench, \textbf{43.5\%} task success on RoboMemArena, and \textbf{42.5\%} on four real-robot tasks. The Status Head adds only 0.24\% to policy inference time.

\section*{Acknowledgment}
We would like to thank Yichao Shen, Jianlong Fu and Jiaolong Yang from Microsoft for helpful discussions.

\apptocmd{\thebibliography}{\setlength{\itemsep}{0pt plus 0.5pt}\setlength{\parsep}{0pt}}{}{}
\bibliographystyle{IEEEtran}
\bibliography{refs}

\clearpage
\appendix
\section{More Experimental Details}
\label{app:experiments}

This section gives the training and evaluation settings for the additional benchmarks of Sec.~\ref{sec:cross_benchmark}, evaluates \method{} on LIBERO-Mem, lists concurrent results on RoboMME and LIBERO-Mem, reports how success under periodic updates varies with the writer-call budget, and specifies the Status Head.

\subsection{Settings for Additional Memory Benchmarks}
\label{app:cross_benchmark}

Table~\ref{tab:cross_benchmark_settings} summarizes the settings for RMBench~\cite{chen2026rmbench} and RoboMemArena~\cite{lei2026robomemarena}. Appendix~\ref{app:libero_mem} reports an additional evaluation on LIBERO-Mem~\cite{chung2025liberomem}.

\noindent\textbf{Model and training.} On each benchmark, we train a separate \method{} policy with the RoboMME architecture, memory pipeline, and hyperparameters, initialized from the pretrained $\pi_{0.5}$ base checkpoint~\cite{black2025pi05} and trained with a batch size of 64 on 8 H100 GPUs. We evaluate the checkpoint after 60k training steps on RMBench and LIBERO-Mem and after 80k steps on RoboMemArena. Transition intervals for Status Head supervision are annotated with Gemini 3.8 Flash~\cite{google2026gemini38flash} on RMBench and LIBERO-Mem and with GPT-6 Astra~\cite{openai2026gpt6astra} on RoboMemArena.

\noindent\textbf{RMBench.} We train on the 500 demonstrations released with RMBench, 50 for each of its ten tasks. Evaluation follows the official script: starting from seed 100000, each candidate seed is first executed by the expert policy and skipped if the expert fails, until 100 valid seeds are collected for each task. We report the nine tasks evaluated in the RMBench paper.

\noindent\textbf{RoboMemArena.} We train on the 2,600 RoboMemArena demonstrations, 100 for each of its 26 tasks. We evaluate 1,326 episodes in total, about 51 per task, and compute TSR and CSR with the official aggregation script.

\begin{table}[h]
\centering
\color{black}
\caption{\textbf{Settings for additional memory benchmarks.}}
\label{tab:cross_benchmark_settings}
\scriptsize
\setlength{\tabcolsep}{5pt}
\renewcommand{\arraystretch}{1.12}
\begin{tabular}{@{}lll@{}}
\toprule
 & \textbf{RMBench}~\cite{chen2026rmbench} & \textbf{RoboMemArena}~\cite{lei2026robomemarena}\\
\midrule
Platform & Dual-arm, RoboTwin~2.0 & Single-arm, LIBERO-based\\
Reported tasks & 9 (5 M(1), 4 M(n)) & 26 (4 / 11 / 7 / 4 per category)\\
Training demonstrations & 50 per task & 100 per task\\
Status annotation & Gemini 3.8 Flash & GPT-6 Astra\\
Writer & Gemini 3.8 Flash & Gemini 3.8 Flash\\
Checkpoint & 60k steps & 80k steps\\
Evaluation episodes & 100 per task & 1,326 in total\\
Metric & Success rate & TSR and CSR\\
Baseline source & Table~I of~\cite{chen2026rmbench} & Table~2 of~\cite{lei2026robomemarena}\\
\bottomrule
\end{tabular}
\end{table}

\subsection{Results on LIBERO-Mem}
\label{app:libero_mem}
We also train and evaluate \method{} on LIBERO-Mem~\cite{chung2025liberomem}, with the model and training settings of Appendix~\ref{app:cross_benchmark}. LIBERO-Mem contains ten tabletop tasks that require object-level memory, such as placing a bowl back on its plate a given number of times or swapping bowls through an empty plate.

\noindent\textbf{Protocol.} We train on 961 demonstrations of the ten LIBERO-Mem tasks. The last 20 demonstrations of each task are held out, and their initial states are used for evaluation. Status Head supervision combines the annotated transition intervals with one transition per gripper release, which marks the end of each placement; releases within 16 frames of an annotated transition are skipped, adding 1,756 transitions in total. Evaluation covers 20 held-out initial states per task, 200 episodes in total, with the per-task step limits of 200 to 675 steps from the official evaluation script. As in that script, an episode always runs to its step limit. Subgoal completion is the fraction of a task's subgoals that have been completed when the episode ends, averaged over all episodes. We fix a state leak in the official evaluation script. Once all subgoals of a task are complete, the simulator sets a flag if the final subgoal stops holding, for example because the policy lifts the bowl again, and reports failure from then on. The official script creates one environment per task and does not clear this flag between episodes, so after one such episode every later episode of the task scores zero. We clear the flag at the start of each episode.

\noindent\textbf{Results.} On subgoal completion, the metric of the benchmark paper, \method{} reaches 58.4\%. The benchmark paper reports 14.8\% for Embodied-SlotSSM, the method proposed with the benchmark, and 5.0\% for $\pi_0$~\cite{black2025pi0}. These baseline results are quoted from the benchmark paper, which used the official script. Appendix~\ref{app:concurrent} lists concurrent results on LIBERO-Mem.

\subsection{Concurrent Work on Memory Benchmarks}
\label{app:concurrent}

\noindent\textbf{RoboMME.} Several memory-augmented policies appeared as preprints in September and October 2026 and also evaluate on RoboMME~\cite{dai2026robomme}. We list them here as related work. Table~\ref{tab:concurrent} quotes the average success rate over the 16 tasks that each paper reports.

SimpleMemVLA~\cite{yin2026simplememvla} gives a Qwen3.5-4B policy a native-video memory and trains one model per benchmark suite. EvoMem-VLA~\cite{na2026evomemvla} adds a state-evolution memory to a Qwen3-VL-4B policy and trains a single policy jointly on all tasks. Gamma~\cite{liu2026gamma} builds a multi-agent memory, with a writer and a reasoner adapted from Qwen3.5-9B and a mechanical audit of what enters the memory, around a fixed $\pi_{0.5}$ executor. \method{} addresses a different question on top of a $\pi_{0.5}$ policy, namely when an online memory should be revised during execution.

\begin{table}[h]
\centering
\color{black}
\caption{\textbf{Concurrent preprints on RoboMME.} Average success (\%) over the 16 tasks, as reported by each paper.}
\label{tab:concurrent}
\scriptsize
\setlength{\tabcolsep}{5pt}
\renewcommand{\arraystretch}{1.12}
\begin{tabular}{@{}llc@{}}
\toprule
\textbf{Method} & \textbf{Backbone} & \textbf{AVG}\\
\midrule
SimpleMemVLA~\cite{yin2026simplememvla} & Qwen3.5-4B & 88.3\\
EvoMem-VLA~\cite{na2026evomemvla} & Qwen3-VL-4B & 82.0\\
Gamma~\cite{liu2026gamma} & Qwen3.5-9B + $\pi_{0.5}$ & 66.0\\
\bottomrule
\end{tabular}
\end{table}

\noindent\textbf{LIBERO-Mem.} ActMem-VLA~\cite{zhao2026actmemvla} steers a frozen, fine-tuned policy with a memory of its executed actions. It reports 80.8\% average success on LIBERO-Mem, together with 65.2\% for $\pi_{0.5}$~\cite{black2025pi05} and 49.5\% for MemoryVLA~\cite{shi2026memoryvla}. There, an episode counts as successful if the task's success condition is met within a task-specific step limit derived from the demonstration lengths. Under the corresponding episode-level criterion with the step limits of the official script, \method{} succeeds in 41.0\% of the episodes.

\subsection{Update Budget}
\label{app:budget}
\begin{figure}[h]
\centering
\includegraphics{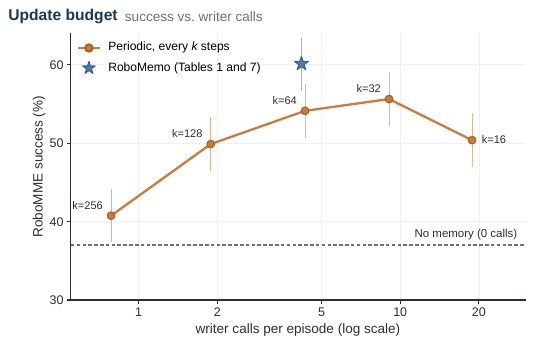}
\caption{\textbf{Update budget.} Success versus writer calls per episode. Periodic runs use Gemini 3.8 Flash; the \method{} point is from Tables~\ref{tab:robomme_main} and~\ref{tab:efficiency}, with a different writer setting.}
\label{fig:budget}
\end{figure}

Figure~\ref{fig:budget} evaluates periodic memory updates every $k\in\{16,32,64,128,256\}$ executed steps with the trained policy of Table~\ref{tab:robomme_main} on the 800 RoboMME test episodes. Success peaks at 55.62\% for $k=32$ and falls to 40.75\% for sparser updates at $k=256$ and to 50.38\% for denser updates at $k=16$.

\subsection{Status Head Architecture}
\label{app:status_head}
Let \(h^a_1,\dots,h^a_n\) be the action-token features of the planned chunk, and let \(r_k=[\Delta a_k;\Delta s_k;\kappa_k]\) collect the action change, state change, and relative age of the \(k\)-th of the last \(K=48\) executed steps. The Status Head computes
\begin{equation}
    c_t=W_c\sum_{k=1}^{K}\operatorname{softmax}_k\!\Bigl(\frac{q^{\top}g(r_k)}{\sqrt{d}}\Bigr)\,g(r_k),\qquad
    (p_s,p_f)=\sigma\Bigl(W\operatorname{LN}\Bigl(\frac{1}{n}\sum_{i=1}^{n}h^a_i+c_t\Bigr)+b\Bigr),
    \label{eq:status_head}
\end{equation}
where \(g\) is a two-layer MLP with SiLU activation, \(q\) is a learned query, and \(d\) is the width of \(g\).

\section{Theoretical Analysis}
\label{app:theory}

\noindent\textbf{Setting.} The task is a POMDP with an observable physical state and a hidden task state $z_t$, such as a count, that changes only at transitions $j=1,\dots,J$. A policy conditioned on $o_t$ and $z_t$ is optimal~\cite{kaelbling1998pomdp}, so memory only needs to track $z_t$. Transition $j$ spans the action steps $[a_j,b_j]$ and the $m_j$ chunks $\alpha_j,\dots,\beta_j$ of $n$ steps. Until it is used, its outcome $Z_j\in\{0,1\}$ is visible only during an interval $I_j\subseteq[a_j,b_j]$ of $\delta_j$ steps, whose timing is independent of $Z_j$. Each writer call receives $N$ frames.

\begin{samepage}
\begin{theorem}[Periodic updates]
\label{thm:periodic}
If the writer is called every $P$ steps at a uniformly random phase and samples its frames at fixed offsets, then, for any writer, every estimate $\hat Z_j$ derived from the memory satisfies
\begin{equation}
\Pr(\hat Z_j\ne Z_j)\;\ge\;\nu_j\Bigl(1-\frac{N\delta_j}{P}\Bigr)_{+},\qquad \nu_j=\min_z\Pr(Z_j=z).
\label{eq:periodic_bound}
\end{equation}
Keeping this error below $\varepsilon<\nu_j$ therefore takes $\Omega(T/(N\delta_j))$ calls in an episode of $T$ steps.
\end{theorem}
\end{samepage}

\begin{theorem}[Status-triggered updates]
\label{thm:localization}
In Algorithm~\ref{alg:controller}, let $c\le1$ and $m_j\le L$, and let at least one chunk separate consecutive transitions.
(a)~If all Status predictions from the chunk before transition $j$ through chunk $\beta_j$ are correct, its window consists of exactly the chunks $\alpha_j,\dots,\beta_j$, and the writer is called less than $n$ steps after $b_j$.
(b)~If each span and final-span prediction errs with probability at most $\epsilon_s$ and $\epsilon_f$ given the past, some transition is mislocalized with probability at most $\sum_{j=1}^{J}[(m_j+2)\,\epsilon_s+m_j\,\epsilon_f]$.
\end{theorem}

\noindent\textbf{Proofs.} For Theorem~\ref{thm:periodic}, the frames at each of the $N$ offsets recur every $P$ steps and hit $I_j$ with probability at most $\delta_j/P$, so with probability at least $1-N\delta_j/P$ the writer receives no frame of $I_j$. This event is independent of $Z_j$, and on it so is the memory, so any estimate errs with probability at least $\nu_j$. For Theorem~\ref{thm:localization}, the negative span predictions at the chunk before transition $j$ close any open window and end the cooldown, the span prediction at $\alpha_j$ opens a window, and the final-span prediction at $\beta_j$ closes it at the end of that chunk. A union bound over these at most $m_j+2$ span predictions, one of them for a replanned chunk, and $m_j$ final-span predictions gives (b).

With correct predictions, one call per transition thus suffices if the frames sampled across its window are at most $\delta_j$ steps apart, as in event-based sampling for control~\cite{astrom2002lebesgue}. The Status-triggered controller therefore needs a number of calls set by the $J$ transitions, whereas the periodic schedule of Theorem~\ref{thm:periodic} needs one that grows with the episode length $T$.

\end{document}